\documentclass[conference]{IEEEtran}
\IEEEoverridecommandlockouts
\usepackage{cite}
\usepackage{amsmath,amssymb}
\usepackage{graphicx}
\usepackage{booktabs}
\usepackage{xcolor}
\usepackage{flushend}
\usepackage[hidelinks]{hyperref}
\usepackage{orcidlink}
\begin{document}

\title{Kinematic Analysis and PID Control of a Pivot-Free Four-Limb Ball-on-Plate Platform with Exact Modelling and Experimental Validation}

\author{\IEEEauthorblockN{Furqan Yousaf\textsuperscript{1,*}\,\orcidlink{0009-0005-5151-9085}, Saad\textsuperscript{1}, Abdul Raheem\textsuperscript{1}, Muhammad Abdullah Sheeraz\textsuperscript{2}\,\orcidlink{0000-0001-6140-2466} and Syed Ahsan Masud Zaidi\textsuperscript{3}}
\IEEEauthorblockA{\textsuperscript{1}\textit{Department of Mechatronics and Control Engineering}\\
\textit{University of Engineering and Technology, Lahore (Main Campus)}
Lahore, Pakistan}
\IEEEauthorblockA{\textsuperscript{2}\textit{Texas A\&M University, }
College Station, TX, USA}
\IEEEauthorblockA{\textsuperscript{3}\textit{Kansas State University, }
Manhattan, KS, USA\\
\textsuperscript{*}Email: 2021mc64@student.uet.edu.pk
}}
\maketitle
\begin{abstract}
Ball-on-plate platforms are often built with four actuators in opposing pairs and no central pivot, and are usually modelled as if the plate turned about a fixed centre. This paper analyses the kinematics of such a platform, a four-limb crank--coupler mechanism driven by stepper motors, validates the analysis on hardware, and evaluates its PID controller against a MATLAB model of the complete loop. A screw-theory analysis shows that the home pose is a constraint singularity: the plate has three instantaneous degrees of freedom with five redundant constraints, yet the rigid mechanism can follow exactly only tilts about one axis at a time. A combined tilt requires a misfit $\varepsilon=\arcsin(\sin\theta_x\sin\theta_y)$, up to 2.5~mm per attach point, which joint clearance and link compliance must absorb. An exact kinematic model that includes the universal-joint offsets is derived with a closed-form inverse. With measured dimensions and no fitted parameter, it predicts the plate tilt measured in single-axis and simultaneous two-axis tests with a root-mean-square error of 0.07--0.08$^\circ$, against 0.33$^\circ$ for the conventional formula. Five hardware trials of the PID controller on the 270~mm axis settle within $\pm3$~mm in $5.8\pm0.2$~s, and from an offset start the ball overshoots the set value by $77\pm12$~mm, whereas the MATLAB model with the same gains and the validated kinematics predicts 17~mm and 3.6~s, which points to unmodelled actuator and joint dynamics.
\end{abstract}


\section{Introduction}
The ball-on-plate system is a standard benchmark for teaching and research in control because it is open-loop unstable, multivariable and easy to observe~\cite{awtar2002,braescu2012}. Most designs support the plate on a central universal joint and tilt it with two actuators~\cite{awtar2002}. Pivot-free designs support the plate only on its actuated limbs; the three-limb 3-RRS and 3-RPS mechanisms are the classical choice~\cite{lee1988,pham2023}. A four-limb layout with actuators in opposing pairs is also popular, because each pair maps directly onto one axis of the touchscreen~\cite{ham2015,ahmed2024}.

Four-limb platforms are normally commanded with equal and opposite angles on each pair and modelled as if the plate turned about a fixed centre~\cite{ham2015}. Four actuators for a two-tilt task, and a mechanism without a pivot, raise questions this model does not answer: how many degrees of freedom the plate has, whether the two pairs can be commanded independently, and how the extra actuator should be used. Overconstrained mechanisms with actuation redundancy have been studied for machining~\cite{xu2019hex4,xu2019jmr}, and redundancy has been used to remove backlash~\cite{muller2005}. To the best of our knowledge, these questions have not been analysed for ball-on-plate platforms.

This paper makes three contributions:
\begin{enumerate}
\item We show that the four-limb layout is singular at its home pose and that combined tilts are incompatible, with a closed-form misfit giving the clearance they need. We also present an exact kinematic model with universal-joint offsets, a closed-form inverse, and three ways to resolve redundancy.
\item Experimental validation of the kinematics on a stepper-driven platform, and a hardware-versus-simulation evaluation of its PID controller with a MATLAB model that shares the firmware's gains.
\end{enumerate}

\begin{figure}[t]
\centering
\includegraphics[width=0.94\columnwidth]{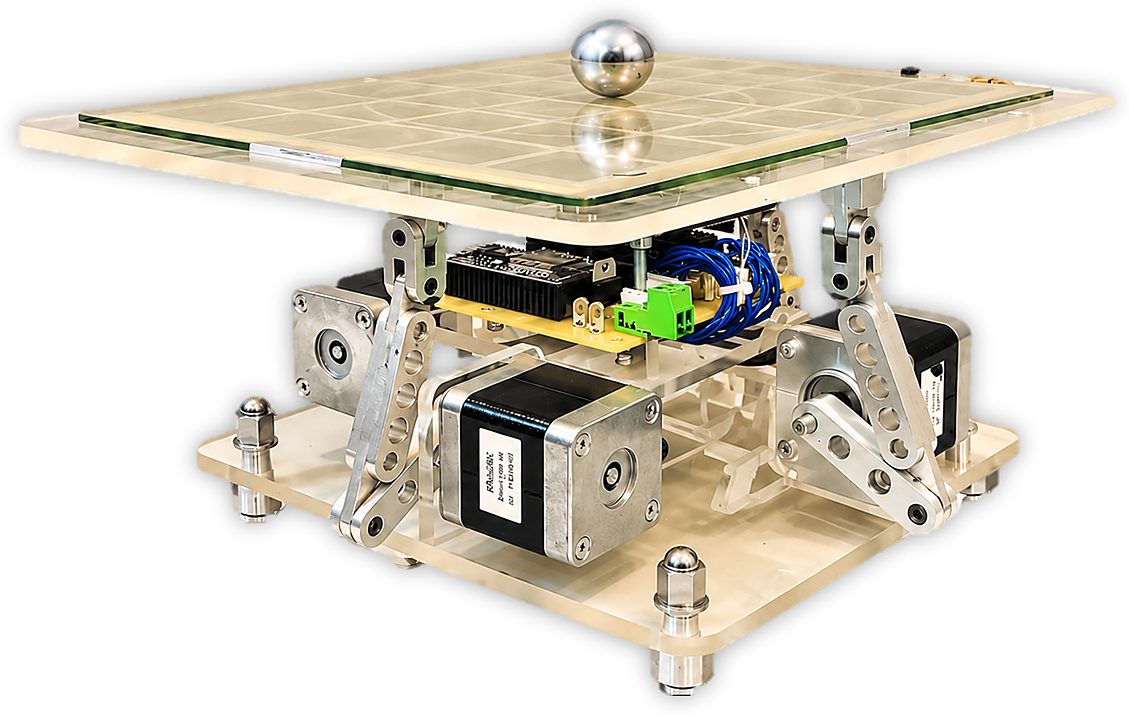}
\caption{Hardware prototype of the pivot-free four-limb platform, with the steel ball on the touchscreen.}
\label{fig:photo}
\end{figure}

\section{System Description}
\begin{figure}[t]
\centering
\includegraphics[width=0.96\columnwidth]{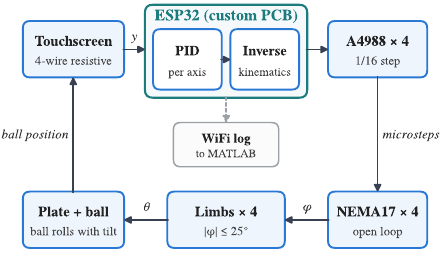}
\caption{Signal chain of the platform. The WiFi link is used for logging only.}
\label{fig:arch}
\end{figure}

The platform (Fig.~\ref{fig:photo}) carries a four-wire resistive touchscreen of $270\times200$~mm on an acrylic plate. Fig.~\ref{fig:arch} shows the signal chain. An ESP32 microcontroller on a custom printed circuit board reads the ball position, runs one PID controller per axis and converts the tilt command into four crank angles. Four A4988 drivers run four NEMA~17 stepper motors at 1/16 microstepping, so one microstep turns a crank by $0.1125^\circ$. A WiFi link streams data to MATLAB for logging only. The limbs are labelled E and W on the $x$ axis and N and S on the $y$ axis; the 270~mm side of the touchscreen lies along $y$.

The motors run open loop. At power-off the cranks rest on the base; at power-on each motor drives a fixed, experimentally calibrated number of microsteps to the home pose, where every crank is horizontal and the plate is level.

\section{Mechanism Geometry}
\begin{figure}[t]
\centering
\includegraphics[width=0.99\columnwidth]{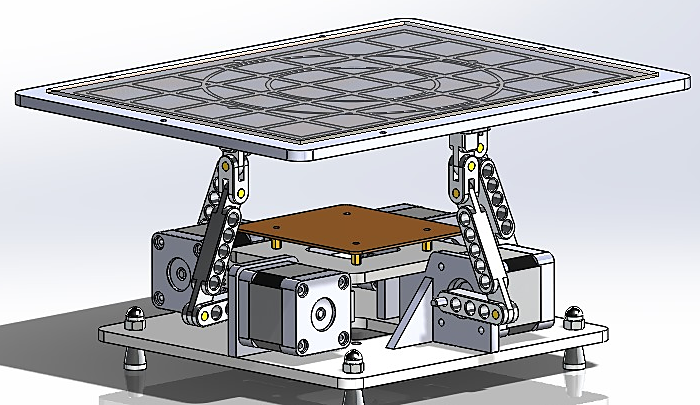}
\caption{CAD model of the platform.}
\label{fig:cad}
\end{figure}

\begin{figure*}[t]
\centering
\includegraphics[width=\textwidth]{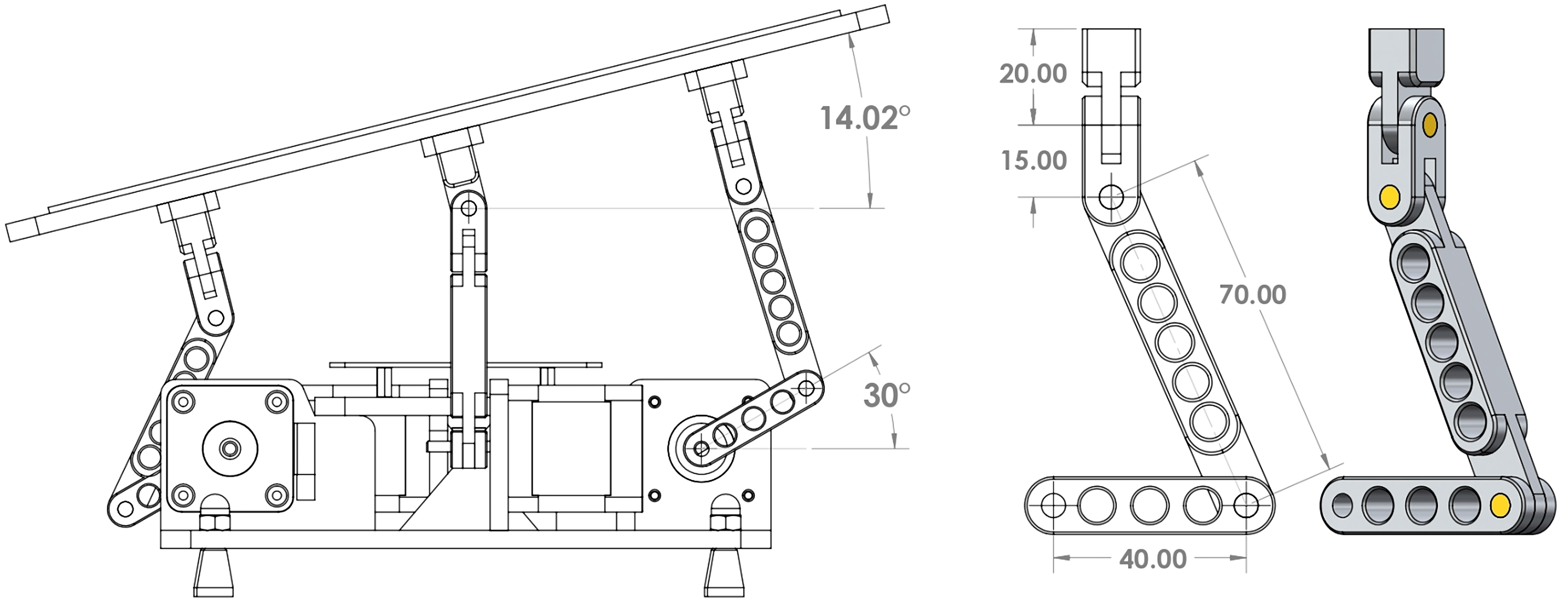}
\caption{CAD drawings of the mechanism. Left: plate at $14.02^\circ$ with the E and W cranks at $\mp30^\circ$ and the N/S limb seen edge-on. Right: one limb with its dimensions in millimetres, and its rendering.}
\label{fig:drawings}
\end{figure*}

Fig.~\ref{fig:cad} shows the CAD model of the platform and Fig.~\ref{fig:drawings} its drawings. Each limb is a crank--coupler chain. The motor turns a crank of length $r$, and a coupler of length $L$ joins the crank tip to a coupler pin. The coupler pin connects to a short link that turns about a cross pin perpendicular to it, held in a block fixed under the plate; the two pins form a universal joint with an offset $o$ between its axes. Crank, coupler and coupler pin turn about parallel axes, so each limb moves in a vertical plane. Table~\ref{tab:params} lists the parameters. The measured shaft-to-plate height of about 100~mm agrees with the 99.4~mm implied by the other dimensions.

\begin{table}[t]
\caption{Platform parameters}
\label{tab:params}
\centering\footnotesize
\begin{tabular}{@{}llp{4.4cm}@{}}
\toprule
Symbol & Value & Meaning\\
\midrule
$r$, $L$ & 40, 70 mm & crank and coupler length\\
$e$ & 12.5 mm & horizontal offset, shaft to coupler pin, at home\\
$a=b$ & 90 mm & attach-point half-spacing, both axes\\
$c$, $o$ & 20, 15 mm & plate to cross pin; cross pin to coupler pin\\
$h_0$ & 64.4 mm & coupler-pin height above shaft at home\\
$a_\mathrm{eff}$ & 80.1 mm & effective spacing of the conventional formula\\
$\Delta\varphi$ & $0.1125^\circ$ & crank angle per microstep\\
$\varphi_\mathrm{max}$ & $\pm25^\circ$ & crank range for smooth operation\\
\bottomrule
\end{tabular}
\end{table}

\section{Mobility and Compatibility Analysis}
\subsection{Mobility count}
The mechanism has $n=14$ links (base, plate and three moving links per limb) and $j=16$ revolute joints. The Gr\"ubler--Kutzbach count gives
\begin{equation}
M = 6(n-1) - 5j = 6\cdot13 - 5\cdot16 = -2,
\end{equation}
which predicts a structure. The count fails for mechanisms with redundant constraints~\cite{gogu2005}, so the mobility was found with screw theory~\cite{kong2007}.

\subsection{Instantaneous mobility}
With its motor free, each limb has four joint twists and imposes two constraint wrenches on the plate. For limb E these are a force along $y$ at the height of its cross pin and a couple about $z$; limb W imposes the same pair, and limbs N and S impose a force along $x$ and a couple about $z$. The eight wrenches span only $\{F_x, F_y, M_z\}$, so at the home pose the plate has three degrees of freedom: tilts $\theta_x$ and $\theta_y$ about axes through the cross-pin lines, and heave $z$. Five constraints are redundant, and four actuators give one degree of actuation redundancy.

\subsection{Finite motion}
The three parallel joints of a limb keep the coupler-pin axis parallel to the motor axis, and the cross pin is perpendicular to the coupler pin and fixed in the plate. For limbs E and W, whose motor axes lie along $y$, the plate-fixed direction $\mathbf{x}_p$ must therefore stay perpendicular to $y$; for limbs N and S, $\mathbf{y}_p$ must stay perpendicular to $x$. Writing $\mathbf{x}_p=(\cos\theta_x,0,-\sin\theta_x)$ and $\mathbf{y}_p=(0,\cos\theta_y,-\sin\theta_y)$, the rigidity of the plate ($\mathbf{x}_p\cdot\mathbf{y}_p=0$) requires
\begin{equation}
\sin\theta_x\,\sin\theta_y = 0 .
\end{equation}
Exact motion is possible only on two branches, a tilt about $y$ with heave or a tilt about $x$ with heave. The branches meet at the home pose, which is thus a constraint singularity~\cite{zlatanov2002}: the first-order analysis sees the tangents of both branches and reports three degrees of freedom, whereas finite motion has two on each branch, as in kinematotropic linkages~\cite{wohlhart1996}. The result does not depend on the universal joints: with spherical top joints, the E and W joint centres both stay in the plane $y=0$, so the plate-fixed vector between them again cannot acquire a $y$ component. A spatial loop-closure solver confirmed that no combined tilt is reachable by the as-built layout or by variants with spherical top joints or offset or rotated limb planes, while it reached every tilt of a 3-RRS control case exactly.

\subsection{Misfit of combined tilts}
\begin{figure}[t]
\centering
\includegraphics[width=\columnwidth]{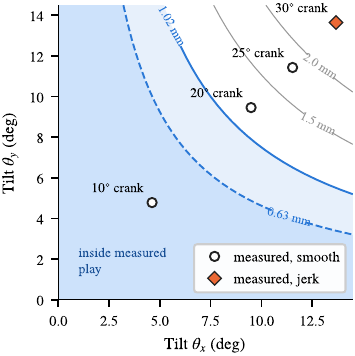}
\caption{Out-of-plane misfit $\delta_m$ per attach point required by a combined tilt. Shading: region inside the measured joint play (0.63--1.02~mm). Markers: mean tilts measured with both pairs at the same crank angle.}
\label{fig:misfit}
\end{figure}

If limbs E and W are satisfied exactly, $\mathbf{y}_p$ deviates from its required direction by
\begin{equation}
\varepsilon = \arcsin(\sin\theta_x \sin\theta_y),
\label{eq:misfit}
\end{equation}
and, with the error shared equally by the two pairs, each attach point is displaced out of its limb plane by $\delta_m = a\sin(\varepsilon/2)$. Fig.~\ref{fig:misfit} maps $\delta_m$: equal tilts of $5^\circ$ need 0.34~mm per attach point, and the largest tilts need 2.5~mm. The hardware realises combined tilts only because joint clearance and link compliance absorb this misfit.

\section{Kinematic Modelling}
\subsection{Limb kinematics}
Let the coupler pin lie at horizontal distance $u$ outward from the motor shaft and height $h$ above it. Loop closure of the crank--coupler chain, $(u-r\cos\varphi)^2+(h-r\sin\varphi)^2=L^2$, gives the crank angle in closed form:
\begin{equation}
\varphi = \arcsin\frac{K}{\sqrt{u^2+h^2}} - \operatorname{atan2}(u,h),
\label{eq:ik}
\end{equation}
with $K=(u^2+h^2+r^2-L^2)/(2r)$. At home, $u=e$ and $h=h_0=\sqrt{L^2-(r-e)^2}$.

\subsection{Plate attachment and inverse kinematics}
For a tilt $\theta$ about the N--S cross-pin line with heave $z$, the E and W coupler pins lie at
\begin{equation}
\mathbf{p}_{E,W} = \begin{bmatrix}0\\ h_0+o+z\end{bmatrix} + \mathbf{R}(\theta)\begin{bmatrix}\pm a\\ -o\end{bmatrix}
\label{eq:pins}
\end{equation}
in the $x$--$z$ plane, measured from the shaft height, where $\mathbf{R}(\theta)$ is the plane rotation with rows $(\cos\theta,\ \sin\theta)$ and $(-\sin\theta,\ \cos\theta)$; a positive $\theta$ lowers the E side. Substituting $u_E=p_{E,x}-(a-e)$, $u_W=-p_{W,x}-(a-e)$ and the vertical components of~\eqref{eq:pins} into~\eqref{eq:ik} gives the E and W crank angles in closed form. The N and S coupler pins lie on the rotation axis and move only with the heave. The forward problem is solved by Newton--Raphson on the two loop-closure equations. An independent spatial loop closure over all 16 joints reproduced the tilt of this planar model to $10^{-14}$ degrees. All models were implemented in MATLAB.

\subsection{The conventional formula}
If $o$ is neglected and the coupler pins are assumed to move only vertically, equal and opposite cranks give
\begin{equation}
\tan\theta = \frac{r}{a}\sin\varphi ,
\label{eq:simple}
\end{equation}
independent of $L$ and $e$. The firmware uses this formula with $a_\mathrm{eff}=80.1$~mm, which reproduces the CAD value of $14.02^\circ$ at $\varphi=30^\circ$ (Fig.~\ref{fig:drawings}). With the real spacing $a=90$~mm it gives only $12.53^\circ$, so the calibrated $a_\mathrm{eff}$ hides the neglected geometry rather than describing the mechanism.

\subsection{Redundancy resolution}
Four actuators drive three degrees of freedom, and a tilt task leaves heave free. Three strategies were compared on the exact model (Table~\ref{tab:strategies}). The \emph{pair} strategy commands equal and opposite cranks on the driven pair and holds the idle pair at $0^\circ$; it is simple but inconsistent, because the driven pair raises the centre while the idle pair holds it, leaving a heave mismatch of 0.40~mm at $25^\circ$ and 0.58~mm at $30^\circ$ (the conventional model overestimates these as 1.48 and 2.03~mm). The \emph{optimal-heave} strategy, which minimises the largest crank angle, adds a small rise of the idle pair, $0.57^\circ$ (5 microsteps) at $25^\circ$ and $0.83^\circ$ (7 microsteps) at $30^\circ$, and is consistent. The \emph{fixed-centre} strategy holds zero heave; it is consistent but asymmetric and gives the smallest range.

\begin{table}[t]
\caption{Redundancy-resolution strategies (exact model)}
\label{tab:strategies}
\centering\scriptsize
\setlength{\tabcolsep}{3pt}
\begin{tabular}{@{}lccc@{}}
\toprule
 & Pair & Optimal heave & Fixed centre\\
\midrule
Idle-pair crank, $25^\circ$/$30^\circ$ & 0 / 0 & $0.57^\circ$ / $0.83^\circ$ & asymmetric\\
Max.\ tilt, $|\varphi|\le25^\circ$ & $11.64^\circ$\textsuperscript{a} & $11.60^\circ$ & $11.27^\circ$\\
Max.\ tilt, $|\varphi|\le30^\circ$ & $13.80^\circ$\textsuperscript{a} & $13.72^\circ$ & $13.23^\circ$\\
Heave mismatch, $25^\circ$/$30^\circ$ & 0.40/0.58 mm & 0 & 0\\
\bottomrule
\multicolumn{4}{@{}p{0.97\columnwidth}@{}}{\textsuperscript{a}Least-squares compromise; 11.27--11.84$^\circ$ and 13.23--14.08$^\circ$ depending on which limb yields.}
\end{tabular}
\end{table}

\section{Resolution and Sensitivity}
The tilt gain $d\theta/d\varphi$ falls from 0.479 at home to 0.414 at $30^\circ$, so one microstep tilts the plate by $0.054^\circ$ at home and $0.047^\circ$ at $30^\circ$. At $\varphi=30^\circ$ the tilt changes by $-0.165^\circ$ per millimetre of error in $a$, $-0.044^\circ$/mm in $e$ and $+0.064^\circ$/mm in $o$; a 0.5~mm error in $a$ costs about $0.08^\circ$, comparable to the spread of the measurements. The joint play measured on the hardware, 0.40--0.65$^\circ$ of plate rotation when the plate edge is pressed with the motors energised, corresponds to 0.63--1.02~mm at the attach points, so equal tilts up to $6.8$--$8.7^\circ$ fit inside the play (Fig.~\ref{fig:misfit}); larger combined tilts rely on link compliance.

\section{Experimental Validation of the Kinematics}
\subsection{Setup}
Plate tilt was measured with an MPU6050 inertial sensor fixed at the plate centre~\cite{mpu6050}, set to $\pm2$~g, a 44~Hz digital low-pass filter and 200~Hz sampling, with a complementary filter (gyroscope weight 0.98). The slope angles $\theta_x=\operatorname{atan2}(-a_x,a_z)$ and $\theta_y=\operatorname{atan2}(-a_y,a_z)$ match the definition used in the model. Each reading is the mean of 300 samples taken after the plate had settled for 1.5~s. Before each run the platform was powered up and homed, the home pose was checked with a protractor and scale, and the sensor was zeroed there. In the \emph{single-axis} test the N and S cranks were held at $0^\circ$ and the E and W cranks were commanded to $\mp\varphi$; the tilt was read with a smartphone inclinometer (iPhone~X). In the \emph{simultaneous} test both pairs were commanded to the same $\varphi$ and the sensor read $\theta_x$ and $\theta_y$ together, in five runs after separate power-ups.

\begin{table}[t]
\caption{Measured and predicted plate tilt (degrees)}
\label{tab:validation}
\centering\scriptsize
\setlength{\tabcolsep}{2.6pt}
\begin{tabular}{@{}cccccc@{}}
\toprule
 & Single-axis & \multicolumn{2}{c}{Simultaneous, mean $\pm$ SD (5 runs)} & Conv.\ & Exact\\
\cmidrule(lr){3-4}
$\varphi$ & $\theta_x$ & $\theta_x$ (E/W) & $\theta_y$ (N/S) & \eqref{eq:simple} & model\\
\midrule
$10^\circ$ & 4.81 & $4.62\pm0.14$ & $4.78\pm0.16$ & 4.96 & 4.76\\
$20^\circ$ & 9.40 & $9.49\pm0.14$ & $9.46\pm0.13$ & 9.69 & 9.38\\
$25^\circ$ & 11.53 & $11.53\pm0.20$ & $11.43\pm0.10$ & 11.92 & 11.60\\
$30^\circ$ & 13.60 & $13.67\pm0.08$ & $13.65\pm0.11$ & 14.02 & 13.72\\
\midrule
\multicolumn{4}{@{}l}{RMSE vs.\ single-axis / simultaneous (pooled mean)} & 0.33/0.33 & 0.07/0.08\\
\bottomrule
\end{tabular}
\end{table}

\begin{figure}[t]
\centering
\includegraphics[width=\columnwidth]{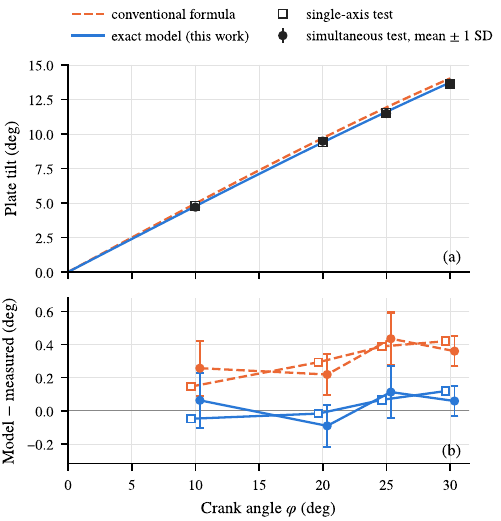}
\caption{(a) Plate tilt against crank angle: conventional formula~\eqref{eq:simple}, exact model and measurements. (b) Model minus measurement; dashed orange: conventional formula, solid blue: exact model, open squares: single-axis test, filled circles: simultaneous test. Bars: $\pm1$ SD of the simultaneous test.}
\label{fig:validation}
\end{figure}

\subsection{Tilt accuracy}
Table~\ref{tab:validation} and Fig.~\ref{fig:validation} compare the measurements with both models. The exact model, using measured dimensions and no fitted parameter, predicts the single-axis tilt within $0.12^\circ$ (RMSE $0.07^\circ$) and the pooled simultaneous mean within $0.11^\circ$ (RMSE $0.08^\circ$), inside about one standard deviation of the run-to-run spread at every angle. The conventional formula overestimates the tilt at every angle, by up to $0.44^\circ$ (RMSE $0.33^\circ$), beyond the run-to-run spread, so its error is systematic. It comes from the geometry neglected in~\eqref{eq:simple}, chiefly the offset $o$, rather than from backlash.

\subsection{Combined tilts and smoothness}
The simultaneous test commands the incompatible combined tilts of Section~IV. Both pairs raise the centre equally, so the heave mismatch of the pair strategy cancels, and each axis should follow its single-axis prediction if the misfit is absorbed. Each axis stayed within $0.17^\circ$ of that prediction. The required misfit at the measured means was 0.30, 1.22, 1.78 and 2.51~mm per attach point at $10^\circ$, $20^\circ$, $25^\circ$ and $30^\circ$ (Fig.~\ref{fig:misfit}). Motion was smooth up to $25^\circ$, beyond the measured play, so out-of-plane clearance and link compliance absorbed about 1.8~mm; at $30^\circ$, with 2.5~mm required, the motion jerked. In the single-axis test a slight jerk was felt above $25^\circ$, where the heave mismatch of the pair strategy (0.40--0.58~mm) approaches the lower bound of the measured play.

\section{PID Control: Hardware and MATLAB Model}
\subsection{Controller and tests}
\begin{figure}[t]
\centering
\includegraphics[width=\columnwidth]{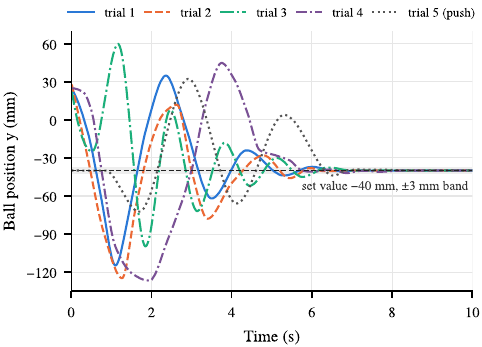}
\caption{Ball position on the $y$ axis in five hardware trials with the PID controller; set value $-40$~mm.}
\label{fig:hwpid}
\end{figure}

The ESP32 runs one PID controller per axis on the touchscreen position every 20~ms. The position is measured in millimetres and converted to centimetres for the controller, which, with $K_p=0.85$, $K_i=0.5$ and $K_d=0.4$, gives the plate-tilt command in degrees. The tilt command is converted to crank angles by the pair strategy and~\eqref{eq:simple}, limited to $\pm25^\circ$. Five trials were recorded on the $y$ axis (270~mm side) with a set value of $-40$~mm (Fig.~\ref{fig:hwpid}). Trials 1--4 start where a manual push left the ball, at $+22$ to $+28$~mm; in trial 5 the ball rested at the set value and was pushed at 0.95~s. The responses are compared through the overshoot past the set value, the settling time to a $\pm3$~mm band, the steady-state error over the last 2~s and the integral of absolute error (IAE).

\subsection{MATLAB model}
The model reproduces the loop of Fig.~\ref{fig:arch}. The touchscreen is sampled every control period with 12-bit resolution and one period of delay. The PID uses the hardware gains with a clamped integrator. The firmware's formula~\eqref{eq:simple} converts the tilt command into crank angles, the steppers follow with 1/16-microstep quantisation and speed and acceleration limits, and the plate tilt follows from the exact model of Section~V. The ball is a solid sphere rolling without slip,
\begin{equation}
\ddot y = \tfrac{5}{7}\, g \sin\theta_y - c\,\dot y ,
\end{equation}
with viscous rolling resistance $c$. The model was started from rest at $+25$~mm, the mean start of trials 1--4.

\begin{table}[t]
\caption{PID response on the $y$ axis, set value $-40$~mm}
\label{tab:pid}
\centering\scriptsize
\setlength{\tabcolsep}{2.4pt}
\begin{tabular}{@{}lccc@{}}
\toprule
 & \multicolumn{2}{c}{Hardware} & MATLAB\\
\cmidrule(lr){2-3}
 & Trials 1--4 & Trial 5 (push) & model\textsuperscript{c}\\
\midrule
Overshoot past set value (mm) & $76.6\pm12.4$ & 72.4\textsuperscript{a} & 17.2\\
Overshoot (\% of offset) & $118\pm16$ & -- & 26\\
Time of largest overshoot (s) & $1.53\pm0.41$ & 1.95\textsuperscript{b} & 1.44\\
Settling time, $\pm3$ mm (s) & $5.82\pm0.20$ & 5.70\textsuperscript{b} & 3.56\\
Steady-state error (mm) & $<0.3$ & $<0.3$ & 0.08\\
IAE (m\,s) & $0.19\pm0.06$ & 0.15\textsuperscript{b} & 0.059\\
\bottomrule
\multicolumn{4}{@{}p{0.97\columnwidth}@{}}{\textsuperscript{a}Excursion past the set value on the return; the push itself displaced the ball by 32~mm. \textsuperscript{b}Measured from the push. \textsuperscript{c}Start from rest at $+25$~mm.}
\end{tabular}
\end{table}
\subsection{Results}
\begin{figure}[t]
\centering
\includegraphics[width=\columnwidth]{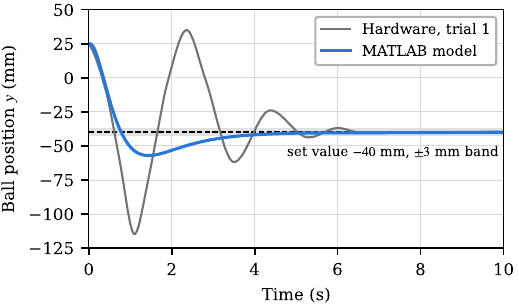}
\caption{Ball position on the $y$ axis from a start at $+25$~mm: MATLAB model with the hardware gains, and hardware trial~1.}
\label{fig:simhw}
\end{figure}

All five hardware trials reached the set value and stayed within $\pm3$~mm after 5.6--6.0~s, with a residual error below the 0.3~mm resolution of the recorded traces (Table~\ref{tab:pid}). In trials 1--4 the ball passed the set value by $76.6\pm12.4$~mm, on average 118\% of the initial offset. In trial 5 the push displaced the ball by 32~mm, and on its return the ball passed the set value by 72~mm, which shows the low damping of the loop with the present gains. Fig.~\ref{fig:simhw} compares the MATLAB model with trial~1. The two responses are close for about the first 0.5~s, while the ball accelerates towards the set value, and the model reaches its largest overshoot at 1.44~s, within the spread of the hardware ($1.53\pm0.41$~s). The model, however, passes the set value by only 17.2~mm (26\% of the offset) and settles in 3.56~s, against $76.6\pm12.4$~mm and $5.82\pm0.20$~s on the hardware. The integral of absolute error is correspondingly about three times larger on the hardware ($0.19\pm0.06$ against 0.059~m\,s), while both reach the set value without measurable steady-state error owing to the integral action. Because the model reproduces the time of the first overshoot but not its size, the hardware loop appears to carry additional phase lag from actuator delay and joint backlash, rather than a different plant gain, which lowers its damping without changing its dominant time scale. Since the model shares the gains, the firmware's formula and the validated plate kinematics, the difference points to effects it leaves out: the response of the open-loop steppers under load, including lost steps, the clearance taken up by the joints when the plate reverses, and the noise and filtering of the touchscreen. The model thus indicates the damping these gains would give with steppers that never lose steps and joints without clearance.

\section{Discussion}
The analysis shows that a four-limb cross layout with planar limbs is not a rigid two-axis tilt mechanism: it tilts exactly about one axis at a time, and every combined tilt is held by clearance and compliance. This explains why such platforms work in practice, since balancing needs combined tilts of a few degrees, which fit within ordinary joint play (Fig.~\ref{fig:misfit}). It also gives a counter-intuitive design rule: tighter joints, for example precision bearings, would make the platform bind at combined tilts unless the combined workspace is limited. The clearance budget should therefore be sized for $\delta_m$ at the largest combined tilt in use, the redundant actuator should be commanded consistently with the optimal-heave strategy, which removes the heave mismatch at almost no cost in range (Table~\ref{tab:strategies}), and layouts in which no two limbs constrain the same plate-fixed direction, such as a 3-RRS~\cite{pham2023}, are preferable when large combined tilts are needed with rigid joints.

The study has limitations. The single-axis test was a single run with a smartphone inclinometer, and the tilt tests covered positive crank angles only. The MPU6050 is a low-cost sensor, the joint play was measured coarsely, and smoothness was judged by feel. The controller still uses the conventional formula, its gains give a lightly damped response, and the MATLAB model omits the load dynamics of the steppers and the joint clearance.

\section{Conclusion}
The pivot-free four-limb ball-on-plate platform has three instantaneous degrees of freedom and five redundant constraints at its home pose, but its rigid mechanism can follow only single-axis tilts exactly. Combined tilts require a misfit $\varepsilon=\arcsin(\sin\theta_x\sin\theta_y)$, up to 2.5~mm per attach point, which the hardware absorbs smoothly up to about 1.8~mm. An exact kinematic model with the universal-joint offsets predicts the measured tilt with an RMSE of 0.07--0.08$^\circ$ and no fitted parameter, against 0.33$^\circ$ for the conventional formula. On the hardware, the PID controller settles the ball within $\pm3$~mm in $5.8\pm0.2$~s, while a MATLAB model of the loop with the same gains predicts a better-damped response, with 17~mm of overshoot against 77~mm, which points to unmodelled actuator and joint dynamics. Future work will run the optimal-heave inverse kinematics on the ESP32, retune the gains with the model, add crank encoders and extend the tests to negative angles.

\section*{Acknowledgment}
The University of Engineering and Technology, Lahore's Department of Mechatronics and Control Engineering is acknowledged by the authors for providing laboratory space and technical assistance during the prototype's development and testing.

\end{document}